%% file: main_arxiv.tex
\documentclass[11pt,twocolumn,letterpaper]{article}

\usepackage[margin=0.85in]{geometry}
\usepackage[T1]{fontenc}
\usepackage{lmodern,microtype}

\usepackage{graphicx,amsmath,amssymb,booktabs}
\usepackage[dvipsnames]{xcolor}
\usepackage{caption,subcaption,xspace}
\usepackage[shortlabels,inline]{enumitem}
\usepackage[numbers,sort&compress]{natbib}

\input{preamble}
\usepackage[hidelinks]{hyperref}
\usepackage[capitalize]{cleveref}

\title{Accelerating R3GANs}
\author{
Mohamed Elashmouney\textsuperscript{1,2}\thanks{Work done during an internship at KAUST.}
\qquad
Maurizio Filippone\textsuperscript{1}
\\[6pt]
\textsuperscript{1}King Abdullah University of Science and Technology (KAUST), Thuwal, Saudi Arabia
\\
\textsuperscript{2}Khalifa University, Abu Dhabi, UAE
\\
{\small 100064807@ku.ac.ae, maurizio.filippone@kaust.edu.sa}
}
\date{}

\begin{document}
\maketitle

\input{sec/0_abstract}
\input{sec/1_intro}
\input{sec/2_background}
\input{sec/3_methodology}

\input{sec/4_results}
\input{sec/5_conclusion}

{\small
\bibliographystyle{ieeenat_fullname}
\bibliography{main}
}

\clearpage
\appendix
\section*{Supplementary Material}
\input{sec/6_supp}

\end{document}

%% file: preamble.tex
\usepackage{microtype}
\usepackage{siunitx}
\usepackage{multirow}
\usepackage{booktabs}
\usepackage{tabularx}
\usepackage{dblfloatfix}
\usepackage{cuted}
\usepackage{placeins}
\usepackage{capt-of}
\usepackage{pifont}
\usepackage{float}
\newcommand{\xmark}{\ding{55}}
\newcommand{\cmark}{\ding{51}}

%% file: sec/0_abstract.tex
\begin{abstract}
Generative adversarial networks (GANs) are attractive generative models because, once trained, they require just a single forward pass to produce samples. Training GANs is notoriously challenging due to the adversarial objective, but a recent breakthrough in the regularization of GANs with a relativistic objective, so-called R3GANs, allows them to be trained stably and compete with diffusion models. However, the zero-centered gradient penalties behind this stability make each discriminator update expensive, and training still needs many updates to converge. In this work, we propose strategies to accelerate R3GANs training without replacing their generator or discriminator backbone. First, we evaluate the gradient penalties lazily and on a subset of each batch, which lowers the cost of each update while largely preserving the direction of the discriminator gradient. Second, we initialize the discriminator’s input layer with patch whitening and align its intermediate features with a frozen DINOv2 encoder, which speeds up FID convergence. Our method achieves significant accelerations across several datasets. On FFHQ-64, it reaches the vanilla R3GAN baseline's final FID 3.6× faster in wall-clock time, and it reaches an FID of 1.64 after 20 Mimg compared with 1.95 reported for R3GAN after 100 Mimg.
\end{abstract}

%% file: sec/1_intro.tex
\section{Introduction}

Generative adversarial networks (GANs) are an attractive class of generative
models, because once trained, they can synthesize high-quality images using a single generator
forward pass \cite{goodfellow2014generative}. This property gives GANs a
substantial inference-time advantage over diffusion and flow-based models that
typically require the repeated evaluation of a denoising network
\cite{ho2020denoising,karras2022elucidating}. Fast inference, however,
does not imply inexpensive training. GigaGAN reports a training cost of
4,783 A100 GPU-days on LAION2B-en and COYO-700M, illustrating that scaling adversarial models to
large multimodal settings can require substantial computational resources
\cite{kang2023scaling}. Improving GAN training efficiency is therefore
important not only for reducing energy consumption, but also for shortening
the experimental cycle required to develop and evaluate new models.

GAN training itself remains challenging because adversarial optimization
couples two networks that are trained jointly. The resulting dynamics can exhibit
oscillatory or non-convergent behavior \cite{li2018limitations,mescheder2018which},
mode collapse \cite{metz2017unrolled}, and discriminator overfitting that can
ultimately destabilize training \cite{karras2020limiteddata}. Consequently,
successful GAN variants have historically relied on carefully designed
regularization and optimization strategies. Zero-centered discriminator
gradient penalties, in particular, provide local convergence guarantees under
suitable assumptions \cite{mescheder2018which}. Recent work has also
motivated the importance of GAN regularization from a complementary
probabilistic perspective, relating regularization and loss-landscape
smoothness to improved generalization \cite{filippone2026bridging}.

Huang et al.~\cite{huang2025r3gan} revisit this problem and propose R3GAN by constructing a simplified modern GAN baseline
around a regularized relativistic objective \cite{jolicoeur2019relativistic}. In particular, it combines the relativistic paired GAN
objective with zero-centered \(R_1\) and \(R_2\) gradient penalties, providing
improved local convergence properties while retaining strong sample diversity.
This stable objective enables R3GAN to remove several historical components of
StyleGAN and replace its backbone with modern residual-network design,
initialization, grouped convolutions, and improved resampling. The resulting
model achieves competitive Fréchet Inception Distance (FID) across several
image-generation benchmarks.

However, optimization stability and training efficiency are distinct
objectives. Although the regularization used by R3GAN makes training more
reliable, evaluating input-gradient penalties introduces additional
differentiation through the discriminator and can constitute a substantial
fraction of the training cost. Thus, we study methods that can reduce the overhead caused by $R_1$ and $R_2$ regularization and also reduce the number of iterations needed to reach the same FID by adding patch whitening layers to the discriminator and utilizing spatial representation alignment regularization to the discriminator objective.  

Several directions have previously been explored to reduce GAN training cost.
Lazy regularization evaluates expensive penalties only once every several
optimization steps \cite{karras2020stylegan2}, while one-stage GAN training
reduces duplicated computation by decomposing and combining the generator and
discriminator updates \cite{shen2021training}. Other methods accelerate
convergence by constructing discriminators from pretrained visual features
\cite{sauer2021projected,chong2024p2d}. These approaches demonstrate that GAN
training can be accelerated, but they also present limitations. Some modify the
fundamental adversarial update, some build the discriminator on large external feature networks,
and others reduce per-iteration computation without directly addressing the
number of iterations required to reach a target quality. A general and
lightweight acceleration strategy for the recently introduced R3GAN baseline
therefore remains largely unexplored.

In this work, we introduce a series of lightweight modifications to
accelerate R3GAN without replacing its generator architecture and with minimal changes to the discriminator.
Our approach acts on two complementary sources of training cost:
\emph{optimization efficiency}, which determines how rapidly sample quality
improves, and \emph{update efficiency}, which determines the computational cost
of each training step. To improve optimization efficiency, we use patch-whitening initialization for the discriminator input layer \cite{jordan2024airbench}. By decorrelating the pixel values within each input patch, whitening is intended to improve the
conditioning and information content of the discriminator features supplied to
the generator. We combine this with representation alignment (REPA)~\cite{yu2025repa,singh2026irepa}, which encourages intermediate discriminator features to preserve semantic and spatial structure from a frozen visual encoder.

Through experiments on several datasets and training settings, we show
that these changes reduce the training cost of R3GAN while improving its
final FID. The main contributions of this paper are as follows:
\begin{itemize}
\item \textbf{Reducing the cost of each update.} In Section~\ref{sec:methods}, we
evaluate the \(R_1\) and \(R_2\) penalties lazily \cite{karras2020stylegan2} and on a subset of the
batch, and we show that the subset penalty gradient stays close in direction in Section~\ref{sec:results}
to the full-batch one. This reduces training time by 36\% on CIFAR-10 with only a small change in FID.

\item \textbf{Accelerating discriminator learning.} In Section~\ref{sec:methods},
we initialize the discriminator input layer with patch whitening and add
spatial representation alignment to the discriminator objective, using a
convolutional adapter of iREPA \cite{singh2026irepa} in place of the token-wise projector of GAT \cite{hyun2026gat}. Combined
with the cheaper updates, these changes reach the baseline's FID up to 3.6 times faster in wall-clock time.

\item \textbf{Understanding the discriminator features.} In
Section~\ref{sec:results}, we measure linear-probe accuracy and
effective rank~\cite{garrido2023rankme} to study how these modifications
change what the discriminator learns.

\end{itemize}

%% file: sec/2_background.tex
\section{Background}

\subsection{Traditional GAN}

Generative adversarial networks (GANs) consist of a generator
\(G_{\theta}\) and a discriminator \(D_{\psi}\)
\cite{goodfellow2014generative}. Given a latent vector
\(z \sim p_z\), and optionally a condition \(c\) \cite{mirza2014conditionalgenerativeadversarialnets}, the generator produces
\[
\tilde{x} = G_{\theta}(z,c),
\]
while the discriminator assigns a scalar score \(D_{\psi}(x,c)\) to real and
generated samples.

Using the general \(f\)-GAN formulation \cite{nowozin2016fgantraininggenerativeneural}, the adversarial objective is
\begin{equation}
\label{eq:traditional_gan}
\begin{aligned}
\min_{\theta}\max_{\psi}\;
\mathcal{L}_{\mathrm{GAN}}
={}&
\mathbb{E}_{(x,c)\sim p_{\mathrm{data}}}\big[f\big(D_{\psi}(x,c)\big)\big]
\\
&+
\mathbb{E}_{\substack{z\sim p_z\\ c\sim p_{\mathrm{data}}(c)}}
\big[f\big(-D_{\psi}(G_{\theta}(z,c),c)\big)\big]
\end{aligned}
\end{equation}
where \(f(t) = -\log\left(1 + e^{-t}\right)\), which recovers the classic GAN
\cite{goodfellow2014generative} and is the choice used by R3GAN
\cite{huang2025r3gan}.

Although GANs can generate high-quality samples efficiently, their adversarial
training may suffer from instability, non-convergence, and mode collapse \cite{li2018limitations, mescheder2018which, metz2017unrolled} due to optimizing two models, $G$ and $D$, through a minimization-maximization approach.

\subsection{Relativistic Paired GAN}

Traditional GANs evaluate real and generated samples independently. In
contrast, the relativistic paired GAN (RpGAN) compares their discriminator
scores directly \cite{jolicoeur2019relativistic}:
\begin{equation}
\label{eq:relative-score}
\Delta_{\psi}(x,z,c)
=
D_{\psi}(x,c) - D_{\psi}(G_{\theta}(z,c),c)
.
\end{equation}

\begin{equation}
\label{eq:rpgan}
\min_{\theta}\max_{\psi}\;
\mathcal{L}_{\mathrm{RpGAN}}
=
\mathbb{E}_{\substack{
(x,c)\sim p_{\mathrm{data}}\\
z\sim p_z
}}
\left[
f\!\left(\Delta_{\psi}(x,z,c)\right)
\right].
\end{equation}

This relative comparison couples real and generated samples and helps reduce
mode-dropping solutions. RpGAN forms the basis of the regularized relativistic
objective used in R3GAN \cite{huang2025r3gan}.

%% file: sec/3_methodology.tex
\section{Methodology}
\label{sec:methods}

We evaluate several training modifications for a conditional R3GAN baseline
across multiple datasets. The goal of these
experiments is to determine whether each modification improves convergence
speed and sample quality under matched training budgets. 
\paragraph{Baseline.}
The baseline uses the standard R3GAN objective, model architecture, and exact
zero-centered gradient penalties on real and generated
images~\cite{huang2025r3gan}. The discriminator loss is
\begin{equation}
\begin{aligned}
    \mathcal{L}^{\mathrm{Adv}}_{\mathrm{D}} = \mathbb{E}_{\substack{
x\sim p_{\mathrm{data}}\\
z\sim p_z
}}
\left[
\operatorname{sp}\!\left(-\Delta_{\psi}(x,z)\right)
\right]
\end{aligned}
\end{equation}
\begin{equation}
\begin{aligned}
\mathcal{L}_{\mathrm{D}}
={}&
\mathcal{L}^{\mathrm{Adv}}_{\mathrm{D}}
+
\frac{\gamma}{2}
\mathbb{E}_{x \sim p_{\mathrm{data}}}
\left[
  \lVert \nabla_x D(x) \rVert_2^2
\right]
\\
&+
\frac{\gamma}{2}
\mathbb{E}_{z \sim p_z}
\left[
  \lVert \nabla_{G(z)} D(G(z)) \rVert_2^2
\right].
\end{aligned}
\end{equation}
\begin{equation}
\begin{aligned}
    \mathcal{L}^{\mathrm{Adv}}_{\mathrm{G}} = \mathbb{E}_{\substack{
x\sim p_{\mathrm{data}}\\
z\sim p_z
}}
\left[
\operatorname{sp}\!\left(\Delta_{\psi}(x,z)\right)
\right]
\end{aligned}
\end{equation}

where $\operatorname{sp}$ denotes softplus function

\paragraph{Patch whitening.}
Following Jordan~\cite{jordan2024airbench}, who showed that
patch-whitening initialization can accelerate CIFAR-10 classification, we
initialize the first layer of the discriminator~$D$ using patch whitening, which is a frozen $2\times2$ convolutional layer with 24 channels, the first 12 filters are initialized as the eigenvectors of the covariance matrix of $2\times2$ patches, scaled by $1/\sqrt{\lambda_i+\epsilon}$, where $\lambda_i$ is the corresponding eigenvalue,
across the training distribution. while the second 12 are the negation of the first 12 \cite{jordan2024airbench}.

\paragraph{Lazy regularization and subset loss.}
To reduce the cost of computing exact gradient penalties, we apply lazy
regularization~\cite{karras2020stylegan2} and evaluate the regularization loss
on a subset smaller than the full training batch. Although these choices can
reduce performance when paired with poorly selected hyperparameters, in our
experiments they improve wall-clock training speed with minimal effects on
stability and FID when appropriately initialized. Huang et al.~\cite{huang2025r3gan} reported a higher FID value using lazy regularization every 8 steps and divergence in several toy datasets. Unless otherwise stated, we use lazy regularization every 4 steps, and we use a batch of 16 samples per GPU for regularization. 

\paragraph{Spatial REPA.}
Following GAT~\cite{hyun2026gat}, we add a representation-alignment loss to
the discriminator objective:
\begin{equation}
\mathcal{L}_{\mathrm{D}}^{\mathrm{total}}
=
\mathcal{L}_{\mathrm{D}} + \lambda_{\mathrm{REPA}}\,\mathcal{L}_{\mathrm{REPA}}.
\end{equation}
We keep $\lambda_{\mathrm{REPA}}=1$ for our experiments.
GAT projects each token independently, as in REPA~\cite{yu2025repa}. We
instead use the $3\times3$ convolutional adapter from iREPA~\cite{singh2026irepa}, so each projected token also sees its neighbors.
The adapter $P_{\psi}$ maps the $\ell$-th discriminator feature map of a real
image $x$ to the teacher dimension, and we interpolate the result to the
DINOv2~\cite{oquab2024dinov2} token grid to get $p_1,\ldots,p_N$. The
discriminator has no $[\mathrm{CLS}]$ token, so their global average
$p_{\mathrm{glob}}$ serves as the global representation.
 
The frozen teacher gives a class token $\hat{h}_{\mathrm{cls}}$ and patch
tokens $\hat{h}_1,\ldots,\hat{h}_N$. Following iREPA~\cite{singh2026irepa}, we
standardize each channel of the patch tokens across the $N$ positions,
$\tilde{h}_i = (\hat{h}_i - \mu)/(\sigma+\epsilon)$, and leave the class token
unchanged. With $d_{\cos}(a,b) = 1 - \cos(a,b)$, the loss averages over all
$N+1$ tokens:
\begin{equation}
\begin{aligned}
\mathcal{L}_{\mathrm{REPA}}
={}&
\frac{1}{N+1}\,
\mathbb{E}_{x}
\bigg[
d_{\cos}\!\left(p_{\mathrm{glob}},\hat{h}_{\mathrm{cls}}\right)
\\
&+
\sum_{i=1}^{N} d_{\cos}\!\left(p_i,\tilde{h}_i\right)
\bigg].
\end{aligned}
\end{equation}
We compute it on real images only. To keep the overhead low, we use DINOv2-S
instead of DINOv2-B and evaluate the loss on a subset of the batch, details in the supplement.

%% file: sec/4_results.tex
\section{Results}
\label{sec:results}

We evaluate generation quality using FID$_{50k}$, KID, and
FD$_{\mathrm{CLIP}}$ and training efficiency using elapsed wall-clock
time using the same training budget and computations. CIFAR-10, CIFAR-100, and CelebA-128 are
evaluated after 10\,Mimg, while FFHQ-64, LSUN Church-64, and Tiny ImageNet-64 are evaluated
after 20\,Mimg. Unless otherwise stated, our final configuration combines
patch whitening (PW), subset-16/lazy-4 gradient penalties (S16/L4), and
Spatial REPA evaluated on a subset of real images using DINOv2-S as a teacher. Wall-clock
measurements exclude the time used for checkpoint FID evaluation.

\subsection{Main Results}

\begin{figure*}[t]
    \centering
    \includegraphics[width=0.92\textwidth]{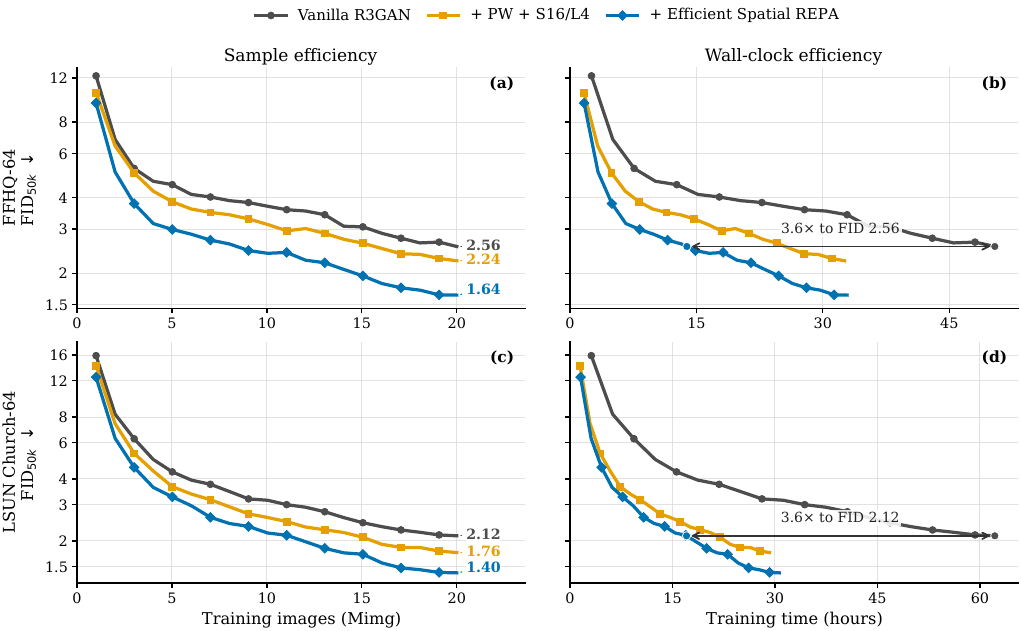}
    \caption{
        Convergence on FFHQ-64 and LSUN Church-64 measured by training progress
        \textbf{(left)} and wall-clock time \textbf{(right)}.
        PW with S16/L4 improves both sample and computational efficiency.
        Results are from single runs; lower is better.
    }
    \label{fig:representative-convergence}
\end{figure*}

Figure~\ref{fig:representative-convergence} illustrates the two sources of
improvement targeted by our method on FFHQ-64 and LSUN Church-64 datasets. PW and S16/L4 reduce the time required
to process a fixed training budget, while Efficient Spatial REPA also
improves the FID trajectory itself. As a result, the complete method reaches
a given image quality substantially earlier in wall-clock time and continues
to a lower final FID.

\begin{table}[!t]
\centering
\caption{
Fixed-budget comparison with Vanilla R3GAN. CIFAR and CelebA models are
evaluated at 10\,Mimg, while FFHQ, LSUN, and Tiny ImageNet models are evaluated at
20\,Mimg. Hours exclude checkpoint FID computation. Lower is better.
}
\label{tab:main-results}

\small
\setlength{\tabcolsep}{4.2pt}
\renewcommand{\arraystretch}{1.12}

\begin{tabular}{@{}lcccc@{}}
\toprule
& \multicolumn{2}{c}{FID $\downarrow$}
& \multicolumn{2}{c}{Hours $\downarrow$} \\
\cmidrule(lr){2-3}
\cmidrule(lr){4-5}
Dataset & Vanilla & Ours & Vanilla & Ours \\
\midrule

CIFAR-10
& 4.131 & \textbf{3.696}
& 11.72 & \textbf{7.76} \\

CIFAR-100
& 5.218 & \textbf{4.449}
& 11.67 & \textbf{7.71} \\

FFHQ-64
& 2.558 & \textbf{1.637}
& 50.41 & \textbf{32.88} \\

LSUN Church-64
& 2.119 & \textbf{1.399}
& 62.18 & \textbf{30.64} \\

CelebA-128
& 3.462 & \textbf{2.900}
& 49.59 & \textbf{33.54} \\

Tiny ImageNet-64 & 9.621 & \textbf{7.278} & 69.04 & \textbf{41.24} \\

\bottomrule
\end{tabular}
\end{table}

Table~\ref{tab:main-results} shows that the improvement extends to different datasets. Our method achieves lower FID and lower
wall-clock training time on every evaluated dataset. FID improves by
10.5--36.0\%, while elapsed training time decreases by 32.4--50.7\%.

The largest reduction in training time occurs on LSUN Church-64, where the training time for the
20\,Mimg training budget decreases from 62.18 to 30.64 hours while FID
improves from 2.119 to 1.399. On FFHQ-64, FID decreases from 2.558 to
1.637 while training time falls from 50.41 to 32.88 hours. The gains are
more moderate on CIFAR-10 and CelebA-128, but the same overall trend remains:
the final configuration consistently obtains better fixed-budget sample
quality while requiring less wall-clock time.

Prior work showed that ImageNet feature leakage from pretrained
discriminators can yield lower FID without corresponding perceptual
improvements \cite{kynkaanniemi2023role}. Since our method uses a pretrained DINOv2 encoder for
discriminator alignment, we additionally report Fr\'echet distance in
CLIP feature space (FD$_{\mathrm{CLIP}}$) to check whether the gains
also appear in a feature space different from both Inception and
the alignment teacher.

\begin{table}[t]
\centering
\caption{
KID$\times10^{3}$ and FD$_{\mathrm{CLIP}}$ at matched training budgets
(lower is better). Both metrics use 50,000 images from the EMA
generator and the full training set as the real reference.
Results are from one trained checkpoint per configuration.
Bold denotes the lower value within each dataset and metric.
}
\label{tab:additional-metrics}

\small
\setlength{\tabcolsep}{3pt}
\renewcommand{\arraystretch}{1.12}

\begin{tabular}{@{}lrrrr@{}}
\toprule
& \multicolumn{2}{c}{KID$\times10^{3}$ $\downarrow$}
& \multicolumn{2}{c}{FD$_{\mathrm{CLIP}}$ $\downarrow$} \\
\cmidrule(lr){2-3}
\cmidrule(l){4-5}
Dataset & Vanilla & Ours & Vanilla & Ours \\
\midrule
CIFAR-10
& \textbf{0.748} & 0.773
& 1.315 & \textbf{1.108} \\

CIFAR-100
& 0.935 & \textbf{0.815}
& 2.219 & \textbf{1.671} \\

FFHQ-64
& 1.090 & \textbf{0.622}
& 2.044 & \textbf{1.292} \\

LSUN Church-64
& 0.705 & \textbf{0.386}
& 2.298 & \textbf{1.473} \\

CelebA-128
& 1.205 & \textbf{0.929}
& 5.098 & \textbf{4.347} \\

Tiny ImageNet-64
& 4.619 & \textbf{2.832}
& 4.524 & \textbf{4.172} \\
\bottomrule
\end{tabular}
\end{table}

The additional metrics in Table~\ref{tab:additional-metrics} show a
similar trend. Fr\'echet distance in CLIP feature space
(FD$_{\mathrm{CLIP}}$) is lower for our method on all six datasets,
with reductions from 7.8\% on Tiny ImageNet to 36.8\% on FFHQ-64.
Kernel inception distance (KID) is lower on five of six datasets.
CIFAR-10 is the exception: KID is slightly higher for our method
(0.773 vs. 0.748), while both FID and FD$_{\mathrm{CLIP}}$ are lower.

\subsection{Component Ablation}

To separate improvements in update efficiency from improvements in
generation quality, we first add the proposed components sequentially on
CIFAR-10.

\begin{table}[!t]
\centering
\caption{
Sequential ablation on CIFAR-10 at 10\,Mimg. Percentage changes are
relative to the preceding row. Hours exclude checkpoint FID computation.
}
\label{tab:cifar10-components}
\small
\setlength{\tabcolsep}{4pt}
\renewcommand{\arraystretch}{1.12}
\begin{tabular}{@{}l r@{\,}l r@{\,}l@{}}
\toprule
Configuration & \multicolumn{2}{c}{FID $\downarrow$}
              & \multicolumn{2}{c}{Hours $\downarrow$} \\
\midrule
Vanilla R3GAN    & 4.131 & & 11.72 & \\
\quad + PW       & 3.884 & {\footnotesize($-6.0\%$)}
                 & 11.70 & {\footnotesize($-0.2\%$)} \\
\quad + S16/L4   & 3.957 & {\footnotesize($+1.9\%$)}
                 & \textbf{7.51} & {\footnotesize($-35.8\%$)} \\
\quad + ES-REPA  & \textbf{3.696} & {\footnotesize($-6.6\%$)}
                 & 7.76 & {\footnotesize($+3.3\%$)} \\
\bottomrule
\end{tabular}
\end{table}

Table~\ref{tab:cifar10-components} shows a clear division between the roles
of the proposed components. Patch whitening improves FID from 4.131 to
3.884 with essentially unchanged training time. Replacing full gradient
penalties with S16/L4 slightly increases the FID while reducing training
time from 11.70 to 7.51 hours, a 35.8\% reduction. Thus, S16/L4 primarily
improves the computational efficiency of each training update rather than
changing the FID trajectory.

Efficient Spatial REPA addresses the complementary objective. Adding it to
PW + S16/L4 improves FID from 3.957 to 3.696 while increasing training time
by only 3.3\%. The final configuration therefore combines a lower-cost
regularization strategy with an auxiliary objective that improves
fixed-budget sample quality.

\begin{table}[t]
\centering
\caption{
Component ablation on CIFAR-10 at 10\,Mimg. Lower is better.
}
\label{tab:cifar10-component-ablation}

\small
\setlength{\tabcolsep}{3.0pt}
\renewcommand{\arraystretch}{1.12}

\begin{tabular}{@{}lccc rr@{}}
\toprule
Configuration
& PW
& S16/L4
& ES-REPA
& FID $\downarrow$
& Hours $\downarrow$ \\
\midrule

Vanilla
& -- & -- & --
& 4.131 & 11.72 \\

PW
& $\checkmark$ & -- & --
& 3.884 & 11.70 \\

PW + S16/L4
& $\checkmark$ & $\checkmark$ & --
& 3.957 & \textbf{7.51} \\

S16/L4 + ES-REPA
& -- & $\checkmark$ & $\checkmark$
& 3.751 & 7.66 \\

Full method
& $\checkmark$ & $\checkmark$ & $\checkmark$
& \textbf{3.696} & 7.76 \\

\bottomrule
\end{tabular}
\end{table}

The component ablation study in Table~\ref{tab:cifar10-component-ablation} confirms
that the components remain complementary. Removing PW from the complete configuration increases FID from 3.696 to 3.751 at nearly the same training time, so PW still contributes when Efficient Spatial REPA is enabled. The speed benefit of S16/L4 is also shown where it reduces training time from 11.70 to 7.51 hours with only a small change in FID.
\subsection{Spatial Representation Alignment}

We next isolate the cost of representation alignment on LSUN Church-64,
where the quality improvement from spatial alignment is particularly clear.

\begin{table}[!t]
\centering
\caption{
Representation-alignment comparison on LSUN Church-64 at 20\,Mimg.
Hours exclude checkpoint FID computation. Lower is better.
}
\label{tab:lsun-repa}

\small
\setlength{\tabcolsep}{4pt}
\renewcommand{\arraystretch}{1.16}

\begin{tabularx}{0.8\columnwidth}{@{}Xcc@{}}
\toprule
Method & FID $\downarrow$ & Hours $\downarrow$ \\
\midrule

Vanilla R3GAN
& 2.119
& 62.18 \\

PW + S16/L4
& 1.757
& \textbf{29.20} \\

\textbf{Spatial REPA}\newline
{\scriptsize DINOv2-B, $3{\times}3$, full batch}
& 1.424
& 38.04 \\

\textbf{ES-REPA}\newline
{\scriptsize DINOv2-S, $3{\times}3$, subset 16}
& \textbf{1.399}
& 30.64 \\

\bottomrule
\end{tabularx}
\end{table}

As shown in Table~\ref{tab:lsun-repa}, spatial representation alignment
provides a substantial improvement in generation quality, but a full-batch
implementation introduces non-negligible computational overhead. Standard
Spatial REPA improves FID from 1.757 to 1.424, but increases training time
from 29.20 to 38.04 hours.

Efficient Spatial REPA retains this improvement at substantially lower cost.
It reaches an FID of 1.399 in 30.64 hours. Relative to full-batch Spatial
REPA, this corresponds to a similar FID value and a 19.5\% reduction
in wall-clock time. Relative to PW + S16/L4 without representation
alignment, it improves FID by 20.4\% for only a 4.9\% increase in training
time. We therefore use the efficient variant in the final model.

Additionally, incorporating Spatial REPA improves the FFHQ-64 result to an FID of 1.64, outperforming the 1.95 reported for R3GAN \cite{huang2025r3gan}, while requiring fewer training images and lower computational cost.
\subsection{Multi-Seed Validation}

We test whether the improvements persist across independent
training runs on CIFAR-10.

\begin{table}[t]
\centering
\caption{
Multi-seed CIFAR-10 validation at 10\,Mimg. FID$_{50k}$ is reported as
mean $\pm$ sample standard deviation over three independently seeded runs.
Lower is better.
}
\label{tab:cifar10-multiseed}

\small
\setlength{\tabcolsep}{5pt}
\renewcommand{\arraystretch}{1.10}

\begin{tabular}{@{}lcc@{}}
\toprule
Configuration & FID $\downarrow$ & $n$ \\
\midrule

Vanilla R3GAN
& $4.175 \pm 0.052$
& 3 \\

PW + Full GP
& $3.894 \pm 0.028$
& 3 \\

PW + S16/L4 GP
& $3.949 \pm 0.058$
& 3 \\

PW + S16/L4 GP + ES-REPA
& $\mathbf{3.694 \pm 0.044}$
& 3 \\

\bottomrule
\end{tabular}
\end{table}

Table~\ref{tab:cifar10-multiseed} confirms the main conclusions of the
single-run ablation. PW improves the mean FID relative to Vanilla R3GAN.
Replacing full gradient penalties with S16/L4 causes only a modest change in
mean FID, from $3.894$ to $3.949$, while providing the substantial runtime
reduction observed above. We therefore interpret S16/L4 primarily as an
efficiency optimization rather than a source of improved sample quality.

The complete configuration achieves the best mean FID,
$3.694 \pm 0.044$. Supporting the conclusion that Spatial REPA provides an additional
quality improvement rather than reflecting a single favorable seed.

\subsection{Discriminator Representations and Gradient Agreement}
\label{sec:diagnostics}

We examine the discriminator representations learned by our method and
the effect of GP subsampling on its training gradients. Experiments use
the final CIFAR-10, CIFAR-100, and LSUN Church-64 checkpoints. Detailed
evaluation protocols are provided in the supplementary material.

\begin{figure*}[t]
    \centering
    \includegraphics[width=\textwidth]{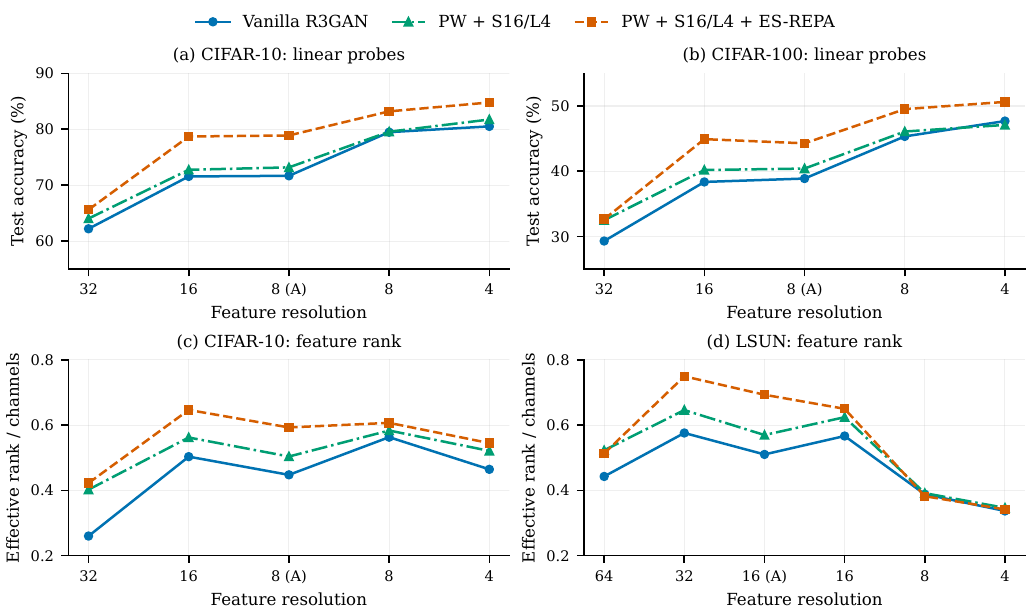}
    \caption{
        \textbf{Discriminator representations.}
        \textbf{(a,b)} Frozen linear-probe accuracy on CIFAR-10 and CIFAR-100.
        \textbf{(c,d)} Effective rank of centered spatial features,
        normalized by channel count, on CIFAR-10 and LSUN Church-64.
        All panels compare Vanilla R3GAN, PW + S16/L4, and the complete
        configuration. Features are extracted after the last residual
        block at each resolution and at the alignment source (A), before
        label conditioning and the REPA projector. Results use one training
        seed per configuration and shared evaluation samples.
    }
    \label{fig:discriminator-diagnostics}
\end{figure*}

\paragraph{Linear separability.}
We evaluate linear classifiers fitted to frozen, globally pooled
discriminator features before label conditioning and the spatial REPA
projector. Each classifier uses 5,000 class-balanced training images,
with regularization selected on 1,000 disjoint validation images.
Evaluation uses all 10,000 official test images of each dataset.

Figure~\ref{fig:discriminator-diagnostics}(a,b) shows higher test accuracy
for the complete method than Vanilla at every evaluated depth on both
datasets. On CIFAR-10, accuracy increases from 71.68\% to 78.90\% at
the alignment source and from 80.52\% to 84.80\% at the final residual
block. On CIFAR-100, the corresponding improvements are from 38.88\%
to 44.28\% and from 47.69\% to 50.63\%. Thus, the improvement is present
both in the features used for alignment and in the final discriminator
representation.

PW + S16/L4 reaches 73.19\% at the alignment source and 81.75\% at the
final block on CIFAR-10. Adding Efficient Spatial REPA increases these
scores by 5.71 and 3.05 percentage points, respectively.
On CIFAR-100, PW + S16/L4 reaches 40.41\% at the alignment source and
47.10\% at the final block. Adding Efficient Spatial REPA increases
these scores by 3.87 and 3.53 percentage points, respectively.

\paragraph{Feature spectra.}
Features whose variance collapses onto a few directions carry little information, even if their total variance is large. Effective rank measures how evenly variance is spread across feature directions, and RankMe~\cite{garrido2023rankme} shows that it correlates with downstream performance of self-supervised representations without needing labels. We use it to test whether PW and spatial REPA make the discriminator's features less redundant. Let $X$ contain the sampled feature
vectors, with each channel centered by its mean, and let $\sigma_i$
be its singular values. Effective rank is
\begin{equation}
    v_i = \frac{\sigma_i}{\sum_j \sigma_j},
    \qquad
    r_{\mathrm{eff}} = \exp\!\left(-\sum_i v_i\log v_i\right).
    \label{eq:feature-effective-rank}
\end{equation}
We report $r_{\mathrm{eff}}/C$, where $C$ is the number of feature
channels. Higher values indicate that variation is distributed more
evenly across feature directions. Sampling and computation details
are provided in the supplementary material.

Figure~\ref{fig:discriminator-diagnostics}(c,d) shows higher effective
rank for the complete method than Vanilla throughout the evaluated
CIFAR-10 layers, while the difference on LSUN is concentrated in
intermediate features. At the alignment source, the unnormalized rank
increases from 343.7 to 455.4 on CIFAR-10 and from 391.8 to 532.3 on
LSUN. PW + S16/L4 reaches 386.9 and 437.5, respectively, placing it
between Vanilla and the complete method at this location on both
datasets. This ordering does not hold at every depth: final-block
ranks are similar on LSUN, with PW + S16/L4 slightly exceeding the
complete configuration.

\paragraph{Gradient agreement under GP subsampling.}
We compare the discriminator gradient computed with subset-16 GP against
a reference that computes GP on the full per-GPU microbatch, at early,
middle, and final checkpoints. Both estimates use the same images and
loss weights, so they differ only in GP subsampling. Table~\ref{tab:gradient-agreement}
reports agreement for the total gradient, which determines the update,
and for the GP gradient alone. The total gradient remains well aligned
with the reference throughout training, with cosine similarity of
0.96--0.98 on CIFAR-10 and above 0.99 on LSUN Church-64. The GP gradient
alone is noisier on CIFAR-10, but its effect is reduced in the total
gradient since GP is one of several terms. As expected for an unbiased random subsample, the relative errors behave like ordinary sampling noise. Results for all subset
sizes are provided in the supplementary material.

\begin{table}[t]
\centering
\caption{
Gradient agreement between subset-16 and full-batch GP at three
training checkpoints. Total includes the adversarial and REPA terms;
GP compares the penalty gradients alone. Values are means over eight
paired per-GPU subsets. Checkpoint details and other subset sizes
are in the supplementary.
}
\small
\label{tab:gradient-agreement}
\setlength{\tabcolsep}{4.8pt}
\begin{tabular}{@{}llcccc@{}}
\toprule
& & \multicolumn{2}{c}{Total} & \multicolumn{2}{c}{GP only} \\
\cmidrule(lr){3-4}
\cmidrule(l){5-6}
Dataset & Mimg & Cos.\ $\uparrow$ & Rel.\ $\ell_2$ $\downarrow$ & Cos.\ $\uparrow$ & Rel.\ $\ell_2$ $\downarrow$ \\
\midrule
CIFAR-10 & 0.5  & 0.977 & 0.215 & 0.872 & 0.538 \\
(16/64)  & 5.0  & 0.958 & 0.287 & 0.829 & 0.657 \\
         & 10.0 & 0.962 & 0.279 & 0.846 & 0.675 \\
\midrule
LSUN     & 1.0  & 0.997 & 0.079 & 0.997 & 0.087 \\
(16/32)  & 10.0 & 0.998 & 0.103 & 0.999 & 0.073 \\
         & 20.0 & 0.999 & 0.093 & 0.999 & 0.069 \\
\bottomrule
\end{tabular}
\end{table}
 

%% file: sec/5_conclusion.tex
\section{Conclusion}

We studied how to reduce the training cost of R3GAN without
sacrificing generation quality. Our approach targets two complementary aspects
of training efficiency. First, patch whitening and spatial REPA
improve the quality of the learned representations and accelerate
FID convergence. Second, subset-based lazy gradient penalties reduce the
computational overhead of the $R_1$ and $R_2$ regularizers while largely
preserving the behavior of full regularization.

Across all datasets we used, the
resulting configuration consistently achieves lower FID while requiring less
wall-clock training time than Vanilla R3GAN. The benefit is particularly
pronounced on the larger image-generation benchmarks. On FFHQ-64, for example,
the proposed method achieves an FID of 1.64 while reaching the final Vanilla
R3GAN FID approximately $3.6\times$ faster. Spatial REPA further
provides most of the quality benefit of full spatial alignment while adding
only a small computational overhead. Multi-seed experiments on CIFAR-10
show that the improvement of the complete method is robust to run-to-run
variation.

These results suggest that substantial gains in GAN training efficiency can be
obtained by jointly improving the cost of regularization and the quality of
intermediate representations, rather than heavily modifying the underlying generator
or discriminator architecture. The magnitude of the speedup remains
dataset-dependent, and our larger-scale experiments are primarily based on
single runs due to their computational cost. Future work could investigate
whether the same principles transfer to larger GAN
architectures and other adversarial objectives. Finally, we only tried DINOv2 as a backbone for the teacher; the use of other pretrained models remains unexplored.

%% file: sec/6_supp.tex
%

\setcounter{dbltopnumber}{2}       
\renewcommand{\dbltopfraction}{0.8}

\begin{table*}[t]
\centering
\caption{
Dataset and backbone configurations. Generator widths are ordered from
$4{\times}4$ to the output resolution, doubling the spatial resolution
at each stage. The discriminator uses the reverse width sequence.
Image counts exclude augmented copies. \cmark{} denotes class-conditional
training; \xmark{} denotes unconditional training.
}
\label{tab:supp-models}
\small
\setlength{\tabcolsep}{5pt}
\renewcommand{\arraystretch}{1.12}
\begin{tabular}{@{}lrccl@{}}
\toprule
Dataset & Training images & Resolution & Conditioning & Generator widths \\
\midrule
CIFAR-10 & 50,000 & $32{\times}32$ & \cmark & $[768,768,768,768]$ \\
CIFAR-100 & 50,000 & $32{\times}32$ & \cmark & $[768,768,768,768]$ \\
FFHQ-64 & 70,000 & $64{\times}64$ & \xmark & $[768,768,768,768,384]$ \\
LSUN Church-64 & 126,227 & $64{\times}64$ & \xmark & $[768,768,768,768,384]$ \\
CelebA-128 & 202,599 & $128{\times}128$ & \xmark & $[768,768,768,768,384,192]$ \\
Tiny ImageNet-200 & 100,000 & $64{\times}64$ & \cmark & $[768,768,768,768,384]$ \\
\bottomrule
\end{tabular}
\end{table*}

\begin{table*}[t]
\centering
\caption{
Training configuration for each dataset. Microbatches and accumulation
counts are per GPU and are written as generator/discriminator values.
LSUN uses BF16 in the four higher-resolution stages, with the
$4{\times}4$ stage, stored parameters, and optimizer states in FP32.
}
\label{tab:supp-training}
\small
\setlength{\tabcolsep}{5pt}
\renewcommand{\arraystretch}{1.12}
\begin{tabular}{@{}lcccccc@{}}
\toprule
Dataset & Budget & Global batch & Microbatch & Accumulation & GPUs & Precision \\
& (Mimg) & & G/D & G/D & & \\
\midrule
CIFAR-10 & 10 & 512 & 64/64 & 1/1 & $8{\times}$V100 & FP32 \\
CIFAR-100 & 10 & 512 & 64/64 & 1/1 & $8{\times}$V100 & FP32 \\
FFHQ-64 & 20 & 256 & 32/32 & 1/1 & $8{\times}$V100 & FP32 \\
LSUN Church-64 & 20 & 256 & 32/32 & 4/4 & $2{\times}$A100 & BF16/FP32 \\
CelebA-128 & 10 & 256 & 16/16 & 2/2 & $8{\times}$V100 & FP32 \\
Tiny ImageNet-200 & 20 & 256 & 16/8 & 2/4 & $8{\times}$V100 & FP32 \\
\bottomrule
\end{tabular}
\end{table*}

\section{Experimental Setup}
\label{sec:supp-setup}

For each dataset, all ablations use the same backbone configuration,
batch size, optimizer hyperparameters, training and augmentation schedules,
precision, training budget, and evaluation protocol. We change only the
enabled components and their stated settings. Shared hyperparameters are
not retuned for individual ablations. The spatial-alignment comparison
additionally varies the teacher model and the number of aligned images,
as specified below.

\subsection{Datasets and Model Configurations}
\label{sec:supp-models}

Table~\ref{tab:supp-models} lists the data and model configurations.
CIFAR-10, CIFAR-100, and Tiny ImageNet use their official training images
at the native resolution. FFHQ uses the aligned images resized to
$64{\times}64$. LSUN Church uses the church-outdoor training split, and
CelebA uses all 202,599 aligned images. For the latter two datasets, we
apply a center crop before resizing. Images are represented in RGB and
mapped to $[-1,1]$.

All backbones use two residual blocks per stage, expansion factor 2,
and a 64-dimensional Gaussian latent vector. A stage of width $C$ uses
cardinality $C/8$, giving 96, 48, and 24 groups for widths 768, 384,
and 192, respectively. Conditional models use label embeddings of
dimension 64 in the generator and 768 in the discriminator. PW changes
the discriminator input mapping, while ES-REPA adds a discriminator
projector and a frozen teacher. The generator architecture is unchanged.

\subsection{Training Hyperparameters}
\label{sec:supp-training}

Table~\ref{tab:supp-training} reports the training budgets, batches, and
hardware. Each iteration performs one discriminator update and one
generator update. Gradient accumulation preserves the global batch size
when several microbatches are required. The listed hardware and network
precision are shared within each dataset comparison.

\begin{table}[t]
\centering
\caption{
Dataset-specific cosine schedules. $H$ is the schedule horizon in Mimg.
Arrows give the configured start and target values; EMA half-life is in
Mimg. The learning-rate and $\beta_2$ endpoints are shared across datasets.
}
\label{tab:supp-schedules}
\footnotesize
\setlength{\tabcolsep}{3.2pt}
\renewcommand{\arraystretch}{1.12}
\begin{tabular}{@{}lcccc@{}}
\toprule
Dataset & $H$ & $\gamma$ & $p_{\mathrm{aug}}$ & EMA \\
\midrule
CIFAR-10/100 & 20 & $.05\!\to\!.005$ & $0\!\to\!.55$ & $0\!\to\!5$ \\
FFHQ/LSUN & 20 & $2\!\to\!.2$ & $0\!\to\!.3$ & $0\!\to\!.5$ \\
CelebA & 10 & $2\!\to\!.2$ & $0\!\to\!.3$ & $0\!\to\!.5$ \\
Tiny ImageNet & 20 & $1\!\to\!.1$ & $0\!\to\!.4$ & $0\!\to\!5$ \\
\bottomrule
\end{tabular}
\end{table}

We use Adam for both networks, with $\beta_1=0$, $\epsilon=10^{-8}$,
and no weight decay. The learning rate follows a cosine schedule from
$2\times10^{-4}$ to $5\times10^{-5}$, while $\beta_2$ follows a cosine
schedule from 0.9 to 0.99. The GP coefficient, augmentation probability,
and generator EMA half-life also follow cosine schedules, with endpoints
given in Table~\ref{tab:supp-schedules}. These schedules have no warmup
or hold period.

CIFAR training ends at 10\,Mimg, halfway through the unchanged
20\,Mimg schedules. Thus, its endpoint values are approximately
$1.25\times10^{-4}$ for the learning rate, 0.945 for $\beta_2$,
0.0275 for $\gamma$, 0.275 for augmentation probability, and
2.5\,Mimg for EMA half-life. The other datasets reach their configured
schedule targets at the training budget.

Training uses random horizontal flips and the R3GAN augmentation
pipeline. The geometric and cutout multipliers are 1, and the brightness,
contrast, luminance-flip, hue, and saturation multipliers are 0.5;
their common probability follows the scheduled $p_{\mathrm{aug}}$.
The same augmentation settings are used across ablations.

\subsection{Component Settings}
\label{sec:supp-components}

\paragraph{Patch whitening.}
We fit the covariance of $2{\times}2$ RGB patches using 5,000 unaugmented
training images, with covariance regularization $\epsilon=5\times10^{-4}$.
The positive and negative whitening filters produce 24 channels, followed
by a learned $1{\times}1$ projection to the first discriminator width.
Reflection padding preserves the input resolution. The whitening filters
remain fixed in FP32. Their bias is trainable for the first 37.5\% of the
training budget and then frozen. These settings are identical in every
PW-enabled ablation.

\paragraph{Subset and lazy gradient penalties.}
Vanilla and full-GP ablations evaluate both real- and fake-image penalties
on every image of each discriminator microbatch at every update. S16/L4
instead samples 16 images per microbatch and evaluates GP every fourth
discriminator update, multiplying its contribution by four on active
updates. Tiny ImageNet uses a subset of four because its discriminator
microbatch contains eight images. The same $\gamma$ schedule is retained,
and the learning-rate and Adam schedules are unchanged when lazy GP is
enabled.

\paragraph{Efficient Spatial REPA.}
We use a frozen DINOv2-S/14 teacher with 384-dimensional features and
$224{\times}224$ inputs. The pretrained model is
\texttt{vit\_small\_patch14\_dinov2.lvd142m}. Real images are resized
bicubically with antialiasing and normalized using the teacher's pretrained
mean and standard deviation. Teacher and discriminator features use the
same augmented real-image view.

\begin{table}[t]
\centering
\caption{
Efficient Spatial REPA settings. Subset sizes are per discriminator
microbatch. GP uses the same subset size, with interval 4 on every dataset.
}
\label{tab:supp-repa-settings}
\footnotesize
\setlength{\tabcolsep}{3.5pt}
\renewcommand{\arraystretch}{1.12}
\begin{tabular}{@{}lcc@{}}
\toprule
Dataset & Source resolution & Subset \\
\midrule
CIFAR-10 & $8{\times}8$ & 16 \\
CIFAR-100 & $8{\times}8$ & 16 \\
FFHQ-64 & $16{\times}16$ & 16 \\
LSUN Church-64 & $16{\times}16$ & 16 \\
CelebA-128 & $32{\times}32$ & 16 \\
Tiny ImageNet-200 & $16{\times}16$ & 4 \\
\bottomrule
\end{tabular}
\end{table}

Alignment uses the output of the second discriminator stage, at spatial
resolution $R/4$ for input resolution $R$. A single $3{\times}3$
convolution with padding 1 maps the discriminator features to the teacher
dimension. The image subset is selected before the projector and teacher
are evaluated. Table~\ref{tab:supp-repa-settings} lists the source
resolutions and subset sizes. The alignment weight
is fixed at 1, and alignment is applied only to real images.

The projected feature map is bilinearly resized to the teacher's
$16{\times}16$ patch grid. Teacher patch features are standardized
per image and channel over spatial positions, using population standard
deviation and $\epsilon=10^{-6}$. Predicted and target features are
then normalized across channels for cosine alignment. We average the
256 patch losses together with one global cosine loss; the latter
compares the pooled projected features with the teacher's class token.

The full-batch Spatial REPA comparison on LSUN uses DINOv2-B/14 with
768-dimensional targets and aligns all 32 real images per discriminator
microbatch. It retains the same source layer, $3{\times}3$ projector
type, teacher input size, alignment weight, and training hyperparameters.
PW and S16/L4 remain enabled in both alignment variants.

\subsection{Evaluation and Timing}
\label{sec:supp-evaluation}

We evaluate the EMA generator at the stated training budget. FID
uses 50,000 generated images and the R3GAN Inception feature implementation,
with the complete unaugmented training image set as the real reference. precision and recall are described in
Sec.~\ref{sec:supp-pr}. KID and FD$_{\mathrm{CLIP}}$ use 50,000 images from the EMA
generator and the complete unaugmented training set as the real
reference. KID uses the same Inception features as FID and uses R3GAN's implementation:
the squared MMD with a cubic polynomial kernel is averaged
over 100 random subsets of at most 1,000 generated and
1,000 real images.
FD$_{\mathrm{CLIP}}$ is the Fr\'echet distance between image
embeddings from the OpenAI CLIP ViT-B/32 image encoder.
Real images are evaluated without horizontal flips.

Wall-clock time measures elapsed training time on the hardware in
Table~\ref{tab:supp-training}, excluding checkpoint FID evaluation.
Times are compared within each dataset, where the hardware, global
batch, and precision are matched. Single-run comparisons use seed 0;
the CIFAR-10 multi-seed results in the main paper report the mean and
sample standard deviation over three independently seeded training runs.
The diagnostic confidence intervals and microbatch standard deviations
below measure uncertainty at fixed checkpoints.

\FloatBarrier

\section{Additional Sample-Quality Metrics}
\label{sec:supp-pr}

\begin{table}[t]
\centering
\caption{
Generative precision and recall at matched training budgets, using the
budgets in Table~\ref{tab:supp-training}. Deltas are computed as Ours
minus Vanilla. Bold denotes the higher value within each dataset and
metric. Results are from one trained checkpoint per configuration,
using 50,000 generated images.
}
\label{tab:generative-precision-recall}
\footnotesize
\setlength{\tabcolsep}{2.6pt}
\renewcommand{\arraystretch}{1.12}
\begin{tabular}{@{}lcccccc@{}}
\toprule
& \multicolumn{3}{c}{Precision $\uparrow$}
& \multicolumn{3}{c}{Recall $\uparrow$} \\
\cmidrule(lr){2-4}
\cmidrule(l){5-7}
Dataset & Van. & Ours & $\Delta P$ & Van. & Ours & $\Delta R$ \\
\midrule
CIFAR-10       & \textbf{.6630} & .6577 & $-.0053$ & .5240 & \textbf{.5512} & $+.0272$ \\
CIFAR-100      & \textbf{.7087} & .6956 & $-.0131$ & .4735 & \textbf{.5098} & $+.0363$ \\
FFHQ-64        & \textbf{.7216} & .6998 & $-.0218$ & .4960 & \textbf{.5645} & $+.0685$ \\
LSUN Church-64 & \textbf{.6548} & .6534 & $-.0014$ & .4641 & \textbf{.5101} & $+.0460$ \\
CelebA-128     & \textbf{.7251} & .7128 & $-.0123$ & .4206 & \textbf{.4571} & $+.0365$ \\
Tiny ImageNet  & \textbf{.6707} & .6588 & $-.0119$ & .4102 & \textbf{.4525} & $+.0423$ \\
\bottomrule
\end{tabular}
\end{table}

\paragraph{Precision and recall.}
We report generative precision and recall~\cite{kynkaanniemi2019improved}
at matched training budgets. Precision assesses sample fidelity, while
recall assesses coverage of the real-data distribution. Evaluation uses
50,000 images generated by the exponential-moving-average generator,
VGG16 features, and a neighborhood size of $k=3$. Vanilla and the complete
configuration use matched latent and class-label streams. Real images are evaluated without horizontal-flip
augmentation. The real reference is the full training set for every
dataset except CelebA-128, where it is capped at 200,000 images.

Table~\ref{tab:generative-precision-recall} shows higher recall across all
six datasets. Recall increases by 0.0272--0.0685, while precision decreases
by 0.0014--0.0218. The largest recall gain occurs on FFHQ-64, where recall
increases from 0.4960 to 0.5645. On every dataset, the recall gain is at
least 2.8 times the precision loss; averaged over datasets, recall rises
by 0.043 and precision falls by 0.011.

Precision measures the fraction of generated samples that fall within the
estimated real-data manifold, and recall measures the fraction of real
samples whose neighborhood is reached by generated samples. A generator
that spreads its samples over more of the data distribution typically
gains recall and places some samples in sparse regions of the real
manifold, where the $k$-nearest-neighbor estimate counts them as outside
it. The measured pattern is consistent with this fidelity--diversity
trade-off: the complete configuration covers more of the distribution,
at a small cost in per-sample fidelity. Metrics that compare whole
distributions (FID, KID, and FD$_{\mathrm{CLIP}}$) improve on all or
nearly all datasets, so the change in coverage outweighs the precision
decrease under these measures. 

\FloatBarrier

\section{Diagnostic Evaluation Details}
\label{sec:supp-diagnostic-details}

We provide the evaluation details for the representation and gradient
diagnostics reported in the main paper. These analyses use the final
seed-0 checkpoints after 10\,Mimg on CIFAR-10 and CIFAR-100, and after
20\,Mimg on LSUN Church-64. Discriminator weights remain fixed throughout evaluation.

\subsection{Linear-Probe Protocol and Uncertainty}
\label{sec:supp-probe-details}

\paragraph{Splits.}
On both CIFAR-10 and CIFAR-100, the probe training and validation sets
contain 5,000 and 1,000 class-balanced images, respectively (500 and 100
per class on CIFAR-10; 50 and 10 per class on CIFAR-100). They are
sampled without overlap from the official training set using a fixed
seed, and CIFAR-100 uses its 100 fine labels. Evaluation uses all
10,000 official test images. The same split indices are shared across
Vanilla, PW + S16/L4, and the complete configuration. The remaining
44,000 training images are not used by the probes, although every
discriminator was trained as a class-conditional GAN on the full
50,000-image training set.

\paragraph{Features.}
Images are mapped to $[-1,1]$ without resizing, cropping, flipping, or
other augmentation. We traverse the frozen discriminator backbone and
stop before the label-conditioned head, so no class labels are provided
to feature extraction. We extract features after the final residual
block of each stage and at the alignment source, which is the output of
the second stage after its downsampling operation and before the
residual blocks of the third stage. Each activation map is globally
average-pooled to a 768-dimensional vector. The input stems are excluded
because Vanilla and PW use structurally different mappings from the
input image.

\paragraph{Ridge probe.}
For each model and layer, we fit a least-squares ridge classifier to
one-hot targets, with an unpenalized intercept. Each feature channel is
standardized using the mean and population standard deviation of the
5,000 probe-training features, and the same transformation is applied
to validation and test features. We select $\alpha$ from $\{10^{-6},10^{-4},10^{-2},1,100\}$ by
validation accuracy, breaking ties toward the smallest value, and do not
refit on the combined training and validation sets. Test labels are used
only for final scoring.

\begin{table}[t]
\centering
\caption{
Linear-probe test accuracy (\%) and selected ridge regularization
$\alpha$ for Vanilla (V), PW + S16/L4 (P), and the complete
configuration (O). A denotes the alignment source. Results use one
training seed and one probe split per dataset.
}
\label{tab:supp-probe-accuracy}
\footnotesize
\setlength{\tabcolsep}{3pt}
\renewcommand{\arraystretch}{1.1}
\begin{tabular}{@{}lccccccc@{}}
\toprule
& \multicolumn{3}{c}{Accuracy (\%) $\uparrow$}
& \multicolumn{3}{c}{Selected $\alpha$} \\
\cmidrule(lr){2-4}
\cmidrule(l){5-7}
Layer & V & P & O & V & P & O \\
\midrule
\multicolumn{7}{@{}l}{\textit{CIFAR-10}} \\
$32{\times}32$   & 62.21 & 64.04 & \textbf{65.62} & $10^{-4}$ & $10^{-4}$ & $10^{-4}$ \\
$16{\times}16$   & 71.57 & 72.76 & \textbf{78.71} & $10^{-4}$ & $10^{-4}$ & $10^{-2}$ \\
$8{\times}8$ (A) & 71.68 & 73.19 & \textbf{78.90} & $10^{-2}$ & $10^{-2}$ & $10^{-2}$ \\
$8{\times}8$     & 79.49 & 79.57 & \textbf{83.21} & $10^{-2}$ & $10^{-2}$ & $10^{-2}$ \\
$4{\times}4$     & 80.52 & 81.75 & \textbf{84.80} & $10^{-6}$ & $10^{-2}$ & $10^{-2}$ \\
\midrule
\multicolumn{7}{@{}l}{\textit{CIFAR-100}} \\
$32{\times}32$   & 29.30 & 32.49 & \textbf{32.65} & $10^{-4}$ & $10^{-4}$ & $10^{-4}$ \\
$16{\times}16$   & 38.36 & 40.19 & \textbf{44.92} & $10^{-6}$ & $10^{-4}$ & $10^{-2}$ \\
$8{\times}8$ (A) & 38.88 & 40.41 & \textbf{44.28} & $10^{-6}$ & $10^{-4}$ & $10^{-6}$ \\
$8{\times}8$     & 45.34 & 46.09 & \textbf{49.52} & $10^{-2}$ & $10^{-2}$ & $10^{-2}$ \\
$4{\times}4$     & 47.69 & 47.10 & \textbf{50.63} & $10^{-2}$ & $10^{-2}$ & $10^{-2}$ \\
\bottomrule
\end{tabular}
\end{table}

\begin{table}[t]
\centering
\caption{
Paired test-accuracy gains of the complete configuration (O) over
Vanilla (V) and PW + S16/L4 (P), in percentage points, with pointwise
95\% paired bootstrap intervals. A denotes the alignment source.
Intervals quantify test-image uncertainty at fixed checkpoints and
probe splits, without multiple-comparison adjustment.
}
\label{tab:supp-probe-uncertainty}
\footnotesize
\setlength{\tabcolsep}{3pt}
\renewcommand{\arraystretch}{1.1}
\begin{tabular}{@{}lcccc@{}}
\toprule
& \multicolumn{2}{c}{O $-$ V}
& \multicolumn{2}{c}{O $-$ P} \\
\cmidrule(lr){2-3}
\cmidrule(l){4-5}
Layer & Gain & 95\% interval & Gain & 95\% interval \\
\midrule
\multicolumn{5}{@{}l}{\textit{CIFAR-10}} \\
$32{\times}32$   & $+3.41$ & $[2.59, 4.23]$ & $+1.58$ & $[0.81, 2.36]$ \\
$16{\times}16$   & $+7.14$ & $[6.36, 7.92]$ & $+5.95$ & $[5.20, 6.72]$ \\
$8{\times}8$ (A) & $+7.22$ & $[6.47, 7.98]$ & $+5.71$ & $[5.01, 6.43]$ \\
$8{\times}8$     & $+3.72$ & $[3.00, 4.44]$ & $+3.64$ & $[2.92, 4.37]$ \\
$4{\times}4$     & $+4.28$ & $[3.56, 5.01]$ & $+3.05$ & $[2.35, 3.76]$ \\
\midrule
\multicolumn{5}{@{}l}{\textit{CIFAR-100}} \\
$32{\times}32$   & $+3.35$ & $[2.63, 4.07]$ & $+0.16$ & $[-0.52, 0.85]$ \\
$16{\times}16$   & $+6.56$ & $[5.78, 7.35]$ & $+4.73$ & $[3.96, 5.50]$ \\
$8{\times}8$ (A) & $+5.40$ & $[4.61, 6.20]$ & $+3.87$ & $[3.07, 4.66]$ \\
$8{\times}8$     & $+4.18$ & $[3.37, 4.99]$ & $+3.43$ & $[2.64, 4.22]$ \\
$4{\times}4$     & $+2.94$ & $[2.14, 3.75]$ & $+3.53$ & $[2.72, 4.34]$ \\
\bottomrule
\end{tabular}
\end{table}

\paragraph{Uncertainty.}
For each comparison, we compute the per-image difference in correctness
between the two models on the shared test set and resample these paired
differences with replacement, using 10,000 bootstrap draws of 10,000
images. The 2.5th and 97.5th
percentiles give the interval endpoints. Probe coefficients and selected
$\alpha$ values remain fixed during resampling, so the intervals do not
include variation across GAN training seeds, probe splits, or
regularization choices.

\paragraph{Results.}
Table~\ref{tab:supp-probe-accuracy} reports the accuracy of all three
configurations at every evaluated layer, and
Table~\ref{tab:supp-probe-uncertainty} reports the paired gains. The
complete configuration is the most accurate at every layer on both
datasets, and all ten intervals for the gain over Vanilla lie above
zero. Over PW + S16/L4, the complete configuration's gains lie above
zero at nine of ten layers; the exception is the first CIFAR-100 stage
($32{\times}32$), where the gain is $+0.16$ points with an interval
that includes zero. The largest gains over PW + S16/L4 occur at the
$16{\times}16$ layer and the alignment source, which is consistent with
spatial alignment acting most strongly at and near the aligned layer.
On CIFAR-100, PW + S16/L4 alone is slightly less accurate than Vanilla
at the final block ($47.10\%$ vs.\ $47.69\%$), so the final-block gain
of the complete configuration comes from Efficient Spatial REPA.
Accuracies are not comparable across the two datasets, which differ in
the number of classes and of training images per class.

\subsection{Feature-Spectrum Computation}
\label{sec:supp-spectrum-details}

For the spatial spectra, all three configurations use the same 10,000
images and 64 spatial positions per image at each layer. CIFAR-10
uses its complete official test set in canonical order. LSUN uses 10,000
images sampled without replacement from its 126,227 training images.
At each layer, the 64 spatial positions per image are sampled with
replacement and reused across models, yielding 640,000 feature
vectors per layer. Images are mapped to $[-1,1]$ and evaluated without
augmentation. Features are centered using the mean over all sampled
vectors, without per-channel variance normalization.

The square roots of the eigenvalues of the centered covariance give
the singular-value weights used in the effective-rank definition in
the main paper~\cite{garrido2023rankme}, with no eigenvalue threshold.
Rank is normalized by the channel count:
768 for the reported CIFAR-10 layers, and 384 at the first LSUN stage
followed by 768 at subsequent layers.

The LSUN analysis describes training-set representations; it is
not a held-out semantic evaluation.

\subsection{Gradient Agreement under GP Subsampling}
\label{sec:supp-gradient-details}
 
\paragraph{Setup.}
We evaluate the complete configuration at three checkpoints per
dataset: early (about 5\% of training), middle (about 50\%), and final.
Each checkpoint uses the GP coefficient $\gamma$ scheduled at that point
in training. At each checkpoint, we compute two estimates of the
discriminator gradient on the same per-GPU microbatch, which contains
$B=64$ images on CIFAR-10 and $B=32$ on LSUN Church-64. The first
computes GP on a random subset $S$ of the microbatch, and the second
computes GP on all $B$ images. Let $g_0$ be the gradient of the
adversarial and REPA losses, and let $h_S$ and $h_B$ be the two GP
gradients. On an active lazy step, the total gradients are
\begin{equation}
g_S = g_0 + 4\gamma\, h_S, \qquad g_B = g_0 + 4\gamma\, h_B.
\end{equation}
We compare both the total gradients and the GP gradients alone, using
cosine similarity, the relative error $\|g_S-g_B\|/\|g_B\|$, and the
norm ratio $\|g_S\|/\|g_B\|$. All other inputs, including the real and
generated images, labels, augmentations, and REPA terms, are shared
between the two estimates, so their difference comes only from GP
subsampling. Gradients include all trainable discriminator parameters
and are taken before optimizer preconditioning. We report the mean over eight paired microbatches.
 
\paragraph{Results.}
Table~\ref{tab:supp-gradient-sweep} reports all evaluated subset sizes.
Cosine similarity increases steadily with subset size at every
checkpoint. At the subset size used in training, the total gradient
remains well aligned with the full-batch reference throughout training,
with cosine similarity of 0.958--0.977 on CIFAR-10 and 0.997--0.999 on
LSUN Church-64, and its norm stays within 4\% of the reference. The GP
gradient alone is noisier on CIFAR-10, with cosine similarity of
0.83--0.87, but remains close to the reference on LSUN Church-64
(at least 0.996).

\begin{table}[!htbp]
\centering
\small
\caption{
Gradient agreement between subset and full-batch GP for selected subset
sizes $|S|$, out of a per-GPU microbatch of $B$ images ($B=64$ on
CIFAR-10 and $B=32$ on LSUN Church-64), at three checkpoints per
dataset. Total includes the adversarial and REPA terms;
GP compares the penalty gradients alone. Ratio is the norm of the subset
gradient divided by the norm of the full-batch gradient. Bold marks the
subset size used in training. Values are means over eight paired
microbatches.
}
\label{tab:supp-gradient-sweep}
\begin{tabular}{@{}cccccc@{}}
\toprule
& \multicolumn{3}{c}{Total gradient} & \multicolumn{2}{c}{GP only} \\
\cmidrule(lr){2-4}
\cmidrule(l){5-6}
$|S|$ & Cos.\ $\uparrow$ & Rel.\ $\ell_2$ $\downarrow$ & Ratio
& Cos.\ $\uparrow$ & Rel.\ $\ell_2$ $\downarrow$ \\
\midrule
\multicolumn{6}{@{}l}{\textit{CIFAR-10, early (0.5\,Mimg, $\gamma=0.050$)}} \\
4 & 0.901 & 0.484 & 1.126 & 0.667 & 1.212 \\
\textbf{16} & \textbf{0.977} & \textbf{0.215} & \textbf{1.027} & \textbf{0.872} & \textbf{0.538} \\
48 & 0.997 & 0.082 & 1.004 & 0.981 & 0.204 \\
\midrule
\multicolumn{6}{@{}l}{\textit{CIFAR-10, middle (5.0\,Mimg, $\gamma=0.043$)}} \\
4 & 0.847 & 0.628 & 1.186 & 0.597 & 1.446 \\
\textbf{16} & \textbf{0.958} & \textbf{0.287} & \textbf{1.022} & \textbf{0.829} & \textbf{0.657} \\
48 & 0.994 & 0.113 & 1.016 & 0.972 & 0.254 \\
\midrule
\multicolumn{6}{@{}l}{\textit{CIFAR-10, final (10.0\,Mimg, $\gamma=0.028$)}} \\
4 & 0.843 & 0.641 & 1.200 & 0.589 & 1.561 \\
\textbf{16} & \textbf{0.962} & \textbf{0.279} & \textbf{1.035} & \textbf{0.846} & \textbf{0.675} \\
48 & 0.995 & 0.100 & 1.012 & 0.975 & 0.240 \\
\midrule
\multicolumn{6}{@{}l}{\textit{LSUN Church-64, early (1.0\,Mimg, $\gamma=1.99$)}} \\
4 & 0.981 & 0.199 & 1.019 & 0.978 & 0.218 \\
\textbf{16} & \textbf{0.997} & \textbf{0.079} & \textbf{1.007} & \textbf{0.997} & \textbf{0.086} \\
24 & 0.999 & 0.047 & 1.001 & 0.999 & 0.052 \\
\midrule
\multicolumn{6}{@{}l}{\textit{LSUN Church-64, middle (10.0\,Mimg, $\gamma=1.09$)}} \\
4 & 0.993 & 0.271 & 1.101 & 0.997 & 0.192 \\
\textbf{16} & \textbf{0.998} & \textbf{0.103} & \textbf{0.982} & \textbf{0.999} & \textbf{0.073} \\
24 & 0.999 & 0.067 & 0.988 & 0.999 & 0.047 \\
\midrule
\multicolumn{6}{@{}l}{\textit{LSUN Church-64, final (20.0\,Mimg, $\gamma=0.200$)}} \\
4 & 0.992 & 0.319 & 1.090 & 0.997 & 0.246 \\
\textbf{16} & \textbf{0.999} & \textbf{0.092} & \textbf{1.013} & \textbf{0.999} & \textbf{0.069} \\
24 & 0.999 & 0.073 & 1.005 & $>$0.999 & 0.056 \\
\bottomrule
\end{tabular}
\end{table}
 
\FloatBarrier